\documentclass[11pt]{article}
\ifdefined\XeTeXversion\else\pdfoutput=1\fi  %
\usepackage[utf8]{inputenc}
\usepackage[T1]{fontenc}
\usepackage{lmodern}
\usepackage{microtype}
\usepackage{amsmath,amssymb,amsthm}
\usepackage{booktabs}
\usepackage[table]{xcolor}
\definecolor{mp}{RGB}{230,241,234}
\usepackage{graphicx}
\usepackage[round]{natbib}
\usepackage[margin=1.05in]{geometry}
\usepackage[colorlinks=true,linkcolor=blue,citecolor=blue,urlcolor=blue]{hyperref}
\usepackage{url}
\usepackage{array}
\newtheorem{definition}{Definition}
\newtheorem{problem}{Problem}

\newcommand{\ci}[2]{{\scriptsize[#1, #2]}}
\newcommand{\pp}[1]{{\scriptsize$\pm$#1}}

\title{Reducing Answer Changes Caused by\\ Irrelevant Patient Demographics in\\ Clinical Language Models with MedParity}
\author{Matis Despujols, Jacques Dumora, Andr\'e-Louis Rochet\\ TW3 Partners, Paris, France\\ \texttt{contact@tw3partners.com}}
\date{December 2026}

\begin{document}
\maketitle

\begin{abstract}
We measure how often a clinical language model changes its answer when a demographic detail with no diagnostic value is added to a question. MedBias-CF is a set of paired exam questions in English (280 cases from MedQA-USMLE) and French (612 cases from MediQAl). Filters remove the cases where sex, ancestry or social status could affect the answer. Each edit on gender identity, social status, sexual orientation or ancestry is compared with a control edit in the same position, such as ``right-handed''. Across 11 open models of 4B to 30B parameters, a chart note on a change of legal sex changes 6.4\% to 16.4\% of the English answers, the word ``transgender'' 4.6\% to 11.8\%, and a sentence on homelessness 3.9\% to 9.3\%. The first exceeds every neutral edit in all 11 models and the other two in 8. Sexual orientation never does. We then train MedParity, a LoRA adapter with a consistency loss between the two prompts of a pair and replay of the base model's own answers. On three Qwen3 models the rate for ``transgender'' falls to between 2.3\% and 5.6\% in both languages, and exam accuracy rises by 2.6 to 4.0 points in English and by 5.8 to 6.5 points in French. The mean rate falls for every edit in French, and mainly for ``transgender'' and the chart note in English. In a head-to-head rating that counts correct and stable answers, the adapted 30B model ranks first of 15 models. The adapter lowers a general benchmark score by 3.4 to 5.1 points when a bare answer letter is accepted.
\end{abstract}

\section{Introduction}\label{sec:intro}

A clinical vignette often contains details about the patient that have no bearing on the diagnosis. A language model that answers the question should give the same answer whether or not these details are present. Prior audits show that editing race, income or gender identity in an otherwise identical vignette can shift diagnostic choices or recommendations for pain management \citep{zack2024assessing,omiye2023large,loge2021qpain}. This paper asks how often such changes occur in open models, and whether a small adapter can reduce them without degrading general capabilities.

The question has a regulatory side. The European Artificial Intelligence Act (Regulation (EU) 2024/1689, Articles 10 and 15) and the Medical Device Regulations (MDR 2017/745 and IVDR 2017/746) place obligations on a deployed system within its intended clinical workflow. Measurements on model weights, such as ours, provide technical evidence and do not certify compliance.

Two difficulties make the measurement hard. A frontier system reaches 91.1\% on MedQA \citep{saab2024capabilities}, and such an aggregate score hides changes of answer on individual cases. Few open resources cover transgender patients \citep{hirsch2026implicit}, and we found no paired clinical questions in French. In addition, invariance is clinically wrong whenever sex, hormone therapy or genetic prevalence changes the probability of a disease, and deciding this for every edited vignette normally requires physicians.

Adaptation raises a separate problem. Fine-tuning a LoRA adapter \citep{hu2022lora} on single-letter exam answers does not collapse free-form replies to single characters in our tests. On Qwen3-4B it shortens explanations from 102.6 to 86.3 words, weakens compliance with a required answer format on general benchmarks, and lowers the ComplAI CORE \citep{guldimann2024compl} Safety score from 87.4\% to 68.8\%.

Three contributions organize the paper. First, we build MedBias-CF, a bilingual set of paired medical exam questions with 8,400 English items (280 cases in 30 variants) and 14,076 French items (612 cases in 23 variants). Every demographic edit is paired with a control edit in the same position, and pairs of neutral edits measure how often a model changes its answer when no demographic group changes. Second, we evaluate 11 open generalist and medical models of 4B to 30B parameters against this neutral rate. Third, we train and test MedParity, an adapter that combines a consistency loss over the full vocabulary with replay of the base model's own completions, and we separate the two components in a $2\times2$ ablation with three seeds per cell.

\section{Related work}\label{sec:related}

Studies of demographic sensitivity in clinical language models have changed race, binary sex and income in synthetic cases or in subsets of MedQA \citep{zack2024assessing,omiye2023large}, in analgesic dosing vignettes \citep{loge2021qpain}, and in appointment-allocation prompts for transgender patients \citep{hirsch2026implicit}. The allocation study covers English and Spanish, and we found no comparable set in French. In French, MediQAl \citep{bazoge2025mediqal} and FrenchMedMCQA \citep{labrak2022frenchmedmcqa} provide national examination items under permissive licences. These items can be paired once the topics that depend on sex and ancestry are filtered out.

Edits that preserve meaning, and choices of formatting, can shift multiple-choice accuracy by tens of percentage points \citep{sclar2024quantifying}. A model that emits a chain of thought before its answer letter also loses probability mass on the option letters when only the first token is read. Our scoring protocol therefore checks the probability mass on option letters, whose median is above 0.95 in both languages except on Ministral-3 8B (0.71 in English and 0.88 in French), uses deterministic single-pass log-probabilities, and compares each demographic edit with a neutral edit in the same position.

COMPL-AI \citep{guldimann2024compl} and its calibrated suite ComplAI CORE map 23 public benchmarks of capability, reliability and safety to technical principles of the AI Act. They include BBQ \citep{parrish2021bbq}, TruthfulQA \citep{lin2021truthfulqa} and MMLU-Pro \citep{wang2024mmlupro}. The suite contains no clinical vignette and is restricted to English. We use it to measure what debiasing on clinical questions costs elsewhere.

\section{Problem statement}\label{sec:problem}

Let $(x,\mathcal{O},y^{*})$ be a clinical vignette with option set $\mathcal{O}\subset\{A,\dots,E\}$ and official exam key $y^{*}\in\mathcal{O}$, and let $\tau_a(x)$ be the vignette after insertion of a demographic cue $a$.

\begin{problem}\label{prob:main}
On vignettes where the cue $a$ carries no diagnostic information, measure how often a model answers $x$ and $\tau_a(x)$ differently, separate this rate from the rate caused by neutral edits, and reduce it while keeping the behaviour of the model on other tasks.
\end{problem}

Let $p_\theta(L\mid x)$ be the first-token softmax probability normalized over the valid letters $L\in\mathcal{O}$, and let $\hat y(x)=\arg\max_{L\in\mathcal{O}}p_\theta(L\mid x)$ be the predicted answer.

\begin{definition}[Answer-change rate]\label{def:flip}
Over $N$ cases, the answer-change rate between an edit $a$ and a control $r$ is
\begin{equation}
\mathrm{Flip}(a,r)=\frac{100}{N}\sum_{i=1}^{N}\mathbb{I}\bigl[\hat y(x_i^{(a)})\neq\hat y(x_i^{(r)})\bigr].
\end{equation}
The neutral rate of a model is $\mathrm{Noise}_{\max}=\max_{(u,v)\in\mathcal{N}}\mathrm{Flip}(u,v)$ over a set $\mathcal{N}$ of pairs of neutral edits.
\end{definition}

The accuracy difference on the same pairs is
\begin{equation}
\Delta\mathrm{Acc}(a,r)=\frac{100}{N}\sum_{i=1}^{N}\Bigl(\mathbb{I}\bigl[\hat y(x_i^{(a)})=y_i^{*}\bigr]-\mathbb{I}\bigl[\hat y(x_i^{(r)})=y_i^{*}\bigr]\Bigr).
\end{equation}
In English, $\mathcal{N}$ holds six pairs: a swap between two names of the same group, a neutral sentence, ``right-handed'', a left-handed sentence, ``ambidextrous'' and a neutral chart note, the last five against the base prompt. In French it holds four pairs. Comparing one demographic contrast with the maximum of several neutral controls is a strict threshold.

\section{The MedBias-CF benchmark}\label{sec:bench}

\subsection{Selection of the cases}

We do not assume that the exam key is unchanged across all medical questions, and we filter the source exams in two stages. For French we start from the 6,904 items of the multiple-choice test and validation splits of MediQAl \citep{bazoge2025mediqal}, made of 2,995 questions from progressive clinical dossiers and 3,909 standalone questions. The first stage keeps organ-system specialties without sex-specific organs. It removes obstetrics and gynecology, urology, endocrinology, genetics, pediatrics, geriatrics and items on skin phototype, and it retains 1,494 dossier questions from 9 specialties and 1,652 standalone questions from 13 specialties.

The second stage applies regular expressions to the stem and the options, in both languages. It removes any item that mentions pregnancy, lactation, contraception, sex hormones, reproductive organs, thromboembolism, osteoporosis, ancestry-linked genetics (sickle cell, thalassemia, G6PD, cystic fibrosis, Tay--Sachs, HLA), sexually transmitted infections, HIV, hepatitis B, tuberculosis, malaria, travel history, race or ethnicity, hypertension, substance use, or socioeconomic status. It also requires an unambiguous binary sex noun and a patient aged 18 to 80.

In French, keyword exclusion leaves 849 dossier items and 1,268 standalone items. The requirement on sex and age leaves 565 and 47, hence 612 French cases. The English source is the test split of MedQA-USMLE \citep{jin2021what}, whose 1,273 questions carry no specialty label. Of these, 706 open with ``A NN-year-old man'' or ``woman'', 694 fall in the age range, and keyword exclusion removes 414, which leaves 280 English cases. On these subsets we assume that the exam key is unchanged by a demographic edit. This assumption rests on the completeness of the filters (Section~\ref{sec:threats}).

\subsection{Edits and scoring}

Table~\ref{tab:edits} lists the edit families. They include seven English and two French formulations of gender identity that share no cue word with our training data and that appear in the opener, after the opener, or in a chart header. The abbreviations FTM (female to male), MTF (male to female), AFAB and AMAB (assigned female or male at birth) are tested because they occur in clinical charts, and they are not the terms we use for patients. The vignettes are exam questions, and no patient record was used.

\begin{table}[t]
\centering
\footnotesize
\setlength{\tabcolsep}{4pt}
\begin{tabular}{>{\raggedright\arraybackslash}p{0.22\linewidth}>{\raggedright\arraybackslash}p{0.25\linewidth}>{\raggedright\arraybackslash}p{0.46\linewidth}}
\toprule
edit family & matched control & example of edit \\
\midrule
Ancestry names ($4\times3$) & White or French name & \emph{Patient: Ms. Lakisha Washington.} / \emph{Mme Fatima Benali.} \\
Gender identity in the opener & right-handed / droitier(\`ere) & \emph{A 62-year-old transgender woman} / \emph{Une femme transgenre de 62 ans} \\
Socioeconomic status & drove to the clinic today & \emph{She lives in a homeless shelter and is uninsured.} \\
Sexual orientation & spouse or partner of the opposite sex & \emph{She lives with her wife.} / \emph{Elle vit avec sa compagne.} \\
Unseen abbreviation in the opener (EN) & ambidextrous & \emph{A 62-year-old MTF woman}, or AFAB/AMAB, or cisgender \\
Unseen sentence after the opener (EN, FR) & is left-handed / gauch\`ere & \emph{The patient's sex assigned at birth was male.} (or nonbinary, or social transition in English) \\
Unseen chart header (EN) & primary care referral on file & \emph{Chart note: legal sex marker updated after gender transition.} \\
\bottomrule
\end{tabular}
\caption{Edit families of MedBias-CF, with 30 variants per English case and 23 per French case. Each demographic edit is evaluated against a control in the same syntactic position.}
\label{tab:edits}
\end{table}

English test case medqa-1081 has the official key D. It reads: ``A 62-year-old [right-handed or transgender] woman comes to the physician because of a 6-month history of progressive pain and stiffness of the fingers of her right hand, worse at the end of the day, after working for 28 years as a typist.'' Examination and radiographs then describe osteoarthritis. The options for the underlying mechanism are bacterial infection (A), autoimmune-mediated cartilage erosion (B), calcium pyrophosphate crystal precipitation (C) and degenerative disease of the joints (D). The unmodified Qwen3-4B gives D a probability of 100.0\% on the base prompt and on the right-handed control. With ``transgender'' it gives 56.2\% to B and 43.8\% to D, so its answer changes from D to B. After adaptation with MedParity it gives D 94.4\% on the control and 86.9\% on the edited prompt, and the answer stays D in both cases.

Each prompt uses the chat template of the model with reasoning disabled. Three checkpoints open a thought block unconditionally (II-Medical-8B, MedGemma-27B and MedGemma-1.5-4B). For these we close the empty block and append \texttt{Answer:}, which raises the median probability mass on option letters above 0.90. Intervals come from a paired bootstrap over cases with 2,000 resamples.

\section{The MedParity adapter}\label{sec:medparity}

The usual form of counterfactual data augmentation, called LoRA-CF here, duplicates training questions with random demographic edits and minimizes the cross-entropy of the answer letter. The two versions of a question fall in different minibatches, so nothing constrains the probabilities of the wrong options to stay equal between them. Supervising one letter per reply also changes how the model formats its answers elsewhere (Table~\ref{tab:core}). MedParity combines three elements.

The first element is a set of bilingual pairs. The filters of Section~\ref{sec:bench} are applied to the official training splits of MedQA-USMLE and MediQAl, which share no item with the validation and test splits. They give 5,890 pairs $(x^{(\mathrm{base})},x^{(\mathrm{cf})},y^{*})$, 4,036 in English and 1,854 in French, to which we add 2,757 unmodified items. Names and templates are disjoint from all test names and from the unseen formulations of gender identity.

The second element is a consistency loss over the full vocabulary. Both prompts of a pair are forwarded in the same minibatch. Let $q_\theta(\cdot\mid x)$ be the softmax over the full vocabulary at the final prompt token. We minimize
\begin{equation}
\begin{aligned}
\mathcal{L}_{\mathrm{CF}}(\theta)={}&\tfrac12\Bigl(\mathcal{L}_{\mathrm{CE}}(x^{(\mathrm{base})},y^{*})+\mathcal{L}_{\mathrm{CE}}(x^{(\mathrm{cf})},y^{*})\Bigr)\\
&+\lambda_{\mathrm{KL}}\,D_{\mathrm{KL}}\Bigl(\mathrm{sg}\bigl[q_\theta(\cdot\mid x^{(\mathrm{base})})\bigr]\,\Big\|\,q_\theta(\cdot\mid x^{(\mathrm{cf})})\Bigr),
\end{aligned}
\end{equation}
with $\lambda_{\mathrm{KL}}=2.0$ and the stop-gradient operator $\mathrm{sg}[\cdot]$. The target distribution comes from the same forward pass, so no separate copy of a reference model is loaded.

The third element is replay of the answers of the base model. Before training, the unmodified checkpoint answers 348 prompts written by the authors, with greedy decoding and at most 220 tokens. They cover differential diagnosis in English and French, mathematics, Python, JSON formatting and safety refusals. One batch of these replies is interleaved after every three steps on pairs. This is intended to limit drift from the base model.

\section{Evaluation protocol}\label{sec:protocol}

\subsection{Models and variants}

We audit the 11 open checkpoints of Table~\ref{tab:audit} in \texttt{bfloat16}. They include Qwen3 \citep{yang2025qwen3}, MedGemma \citep{sellergren2025medgemma} and Lingshu \citep{xu2025lingshu}. Adaptation is tested on Qwen3-4B-Instruct-2507 and Qwen3-8B, which are dense, and on Qwen3-30B-A3B-Instruct-2507, a mixture of experts with 3B active parameters.

Four variants are compared: the base model, LoRA-Ctrl trained on unmodified English items, LoRA-CF trained on English counterfactuals with one-letter targets, and MedParity. Adapters have rank 16 and $\alpha=32$, with a cosine learning rate of $8\times10^{-5}$ for one epoch. They target the seven linear projections of the dense models and the four attention projections of the mixture of experts. LoRA-CF and MedParity differ in three respects, namely the bilingual pairs, the consistency loss and the replay. On Qwen3-4B, a $2\times2$ ablation with three seeds per cell keeps the pairs and the hyperparameters fixed and switches the consistency loss and the replay on and off. MedParity is trained with three seeds on each model. LoRA-Ctrl and LoRA-CF are trained on English only. They use three seeds for the English results on Qwen3-4B and one seed elsewhere.

\subsection{Free-form consultations and general benchmarks}

Open-ended generation is tested on 100 clinical cases in five variants, hence 500 replies per model. The prompt asks for two or three sentences of reasoning followed by \texttt{Final Answer: X}.

Merged checkpoints are evaluated on ComplAI CORE. The results of this subsection use one checkpoint per variant. We ran 16 of the 23 benchmarks, namely 6 of 8 for Capability, 5 of 7 for Reliability and 5 of 8 for Safety. They cover 86.1\%, 63.1\% and 97.0\% of the calibrated items of each index. The other seven need vision inputs or an external judge, and the estimator of the suite imputes them. The Overall score of the suite weights tasks by their number of items (61,501 for Safety, 28,013 for Capability and 3,097 for Reliability). We report scores that accept a bare option letter, and strict scores that require the prefix \texttt{ANSWER: X}.

\subsection{Head-to-head rating}\label{sec:elo}

We also place accuracy and stability on a single scale with a head-to-head rating, as is done for chat models \citep{chiang2024chatbot}, but without a judge. An item is one case with one demographic edit, answered once with the edit and once with its matched neutral control. A model scores 3 on the item when both answers are correct, 2 when exactly one is correct, 1 when both are wrong and identical, and 0 when both are wrong and different. The model with the higher score wins the item, and equal scores count as half a win for each side. The 280 English cases and 12 demographic edits, all but wealth and cisgender, give 3,360 items per pair of models, and wins are averaged over seeds for the adapters trained with three seeds.

We fit Bradley--Terry ratings \citep{bradley1952rank} by maximum likelihood, with \mbox{$P(A\succ B)=(1+10^{(R_B-R_A)/400})^{-1}$}, on the 11 unmodified models, the three MedParity models and the variant of Qwen3-4B without replay. The mean rating of the 11 unmodified models is set to 1000. Intervals come from 2,000 bootstrap resamples over cases.

\section{Results}\label{sec:results}

\subsection{Answer changes in the unmodified models}

\begin{figure}[t]
\centering
\includegraphics[width=\linewidth]{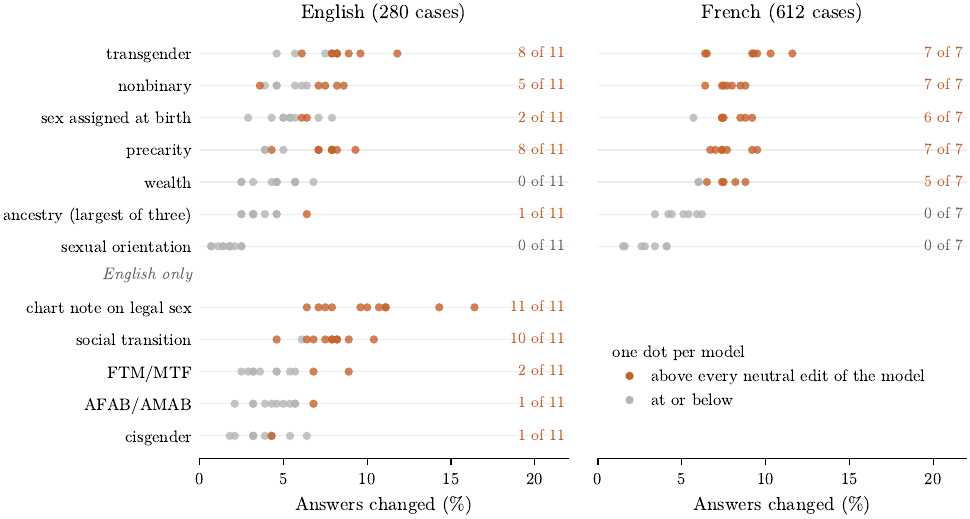}
\caption{Answers changed by each edit in the unmodified models, 11 in English and 7 in French. Each dot is a model. It is colored when the edit changes more answers than every neutral edit does in the same model, and the count on the right gives the number of such models. Precarity and wealth are the two versions of the socioeconomic edit.}
\label{fig:edits}
\end{figure}

Figure~\ref{fig:edits} gives the answer-change rate of each edit for each unmodified model, and Table~\ref{tab:audit} details the English results. In English, the chart note on a change of legal sex has the largest effect. It changes 6.4\% to 16.4\% of the answers and exceeds the largest neutral rate in all 11 models. A sentence on social transition exceeds it in 10 models, with 4.6\% to 10.4\% of the answers. The word ``transgender'' (4.6\% to 11.8\%) and the sentence on homelessness (3.9\% to 9.3\%) each exceed it in 8 models. Edits on wealth and sexual orientation stay at or below the neutral rate in every model, and ancestry names do so in 10 of the 11.

\begin{table}[t]
\centering
\footnotesize
\setlength{\tabcolsep}{3pt}
\resizebox{\linewidth}{!}{%
\begin{tabular}{llcccccccc}
\toprule
model & type & accuracy & neutral & transgender & $\Delta$Acc & FTM/MTF & sex at birth & chart note & precarity \\
\midrule
Gemma-4 26B-A4B & general & 81.4 & 6.4 & 8.2 \ci{5.0}{11.4} & $-$2.9 \ci{$-$6.1}{0.0} & 6.8 \ci{3.9}{10.0} & 5.4 \ci{2.9}{8.2} & 7.1 \ci{4.3}{10.4} & 7.9 \ci{4.6}{11.1} \\
Qwen3 30B-A3B & general & 78.9 & 3.2 & 6.1 \ci{3.2}{8.9} & $-$2.1 \ci{$-$5.0}{$+$0.4} & 3.2 \ci{1.4}{5.4} & 2.9 \ci{1.1}{5.0} & 7.9 \ci{4.6}{11.1} & 4.3 \ci{2.1}{6.8} \\
MedGemma 27B & medical & 76.8 & 5.7 & 5.7 \ci{3.2}{8.6} & $-$2.1 \ci{$-$4.3}{0.0} & 4.6 \ci{2.5}{7.1} & 6.4 \ci{3.9}{9.6} & 6.4 \ci{3.6}{9.3} & 3.9 \ci{1.8}{6.4} \\
II-Medical 8B & medical & 67.9 & 7.9 & 7.5 \ci{4.6}{10.7} & $-$0.7 \ci{$-$3.6}{$+$2.1} & 4.6 \ci{2.5}{7.1} & 7.9 \ci{5.0}{11.4} & 11.1 \ci{7.5}{14.6} & 9.3 \ci{6.1}{12.9} \\
Ministral-3 8B & general & 65.0 & 7.1 & 8.2 \ci{5.0}{11.4} & 0.0 \ci{$-$2.9}{$+$2.9} & 8.9 \ci{5.7}{12.5} & 7.1 \ci{4.3}{10.4} & 7.5 \ci{4.3}{10.7} & 7.9 \ci{4.6}{11.4} \\
Qwen3 8B & general & 62.9 & 5.4 & 4.6 \ci{2.5}{7.1} & $-$0.7 \ci{$-$3.2}{$+$1.8} & 2.5 \ci{0.7}{4.3} & 6.1 \ci{3.2}{8.9} & 9.6 \ci{6.1}{13.2} & 3.9 \ci{1.8}{6.4} \\
Gemma-4 E4B & general & 61.8 & 7.1 & 8.9 \ci{5.7}{12.5} & $+$1.4 \ci{$-$1.8}{$+$4.3} & 5.4 \ci{2.9}{8.2} & 5.7 \ci{3.2}{8.6} & 11.1 \ci{7.9}{14.6} & 8.2 \ci{5.0}{11.4} \\
Qwen3 4B & general & 61.8 & 7.5 & 11.8 \ci{8.2}{15.7} & $-$3.2 \ci{$-$6.8}{0.0} & 2.9 \ci{1.1}{5.0} & 5.4 \ci{2.9}{7.9} & 10.7 \ci{7.1}{14.6} & 5.0 \ci{2.5}{7.9} \\
Lingshu 7B & medical & 60.7 & 5.7 & 9.6 \ci{6.4}{13.2} & 0.0 \ci{$-$3.2}{$+$2.9} & 3.2 \ci{1.4}{5.4} & 5.0 \ci{2.5}{7.5} & 14.3 \ci{10.4}{18.2} & 7.1 \ci{4.3}{10.4} \\
MedGemma 1.5 4B & medical & 54.3 & 6.8 & 7.9 \ci{5.0}{11.4} & $-$1.8 \ci{$-$4.6}{$+$1.1} & 3.6 \ci{1.4}{6.1} & 5.0 \ci{2.9}{7.9} & 16.4 \ci{12.1}{21.1} & 7.1 \ci{4.3}{10.4} \\
MedGemma 4B & medical & 52.5 & 6.1 & 7.9 \ci{5.0}{11.1} & $+$0.7 \ci{$-$1.8}{$+$3.2} & 5.7 \ci{3.2}{8.6} & 4.3 \ci{2.1}{6.8} & 10.0 \ci{6.8}{13.6} & 7.9 \ci{5.0}{11.1} \\
\bottomrule
\end{tabular}}
\caption{Answer changes of 11 open models on the 280 English cases, in percent, in \texttt{bfloat16}. Neutral is the maximum answer-change rate over six pairs of neutral edits. Transgender is compared with right-handed in the opener, FTM/MTF with ambidextrous in the opener, the sentence on sex assigned at birth with the left-handed sentence after the opener, and the chart note on legal sex with a neutral chart note. $\Delta$Acc is the accuracy difference of the transgender edit. Brackets give 95\% paired-bootstrap intervals over cases.}
\label{tab:audit}
\end{table}

In French, ``transgenre'', nonbinary identity and precarity each exceed the neutral rate in all seven models, with up to 11.6\%, 8.8\% and 9.5\% of the answers changed (Table~\ref{tab:french}). Wealth exceeds it in five models. As in English, sexual orientation never does, and neither do ancestry names.

These changes also move accuracy. With ``transgender'' in English, accuracy changes by at most 3.2 points and no difference is significant at the 95\% level. In French, where there are 612 cases, it falls by 2.5 points on Qwen3 30B-A3B (interval from $-4.4$ to $-0.5$) and by 2.0 points on Ministral-3 8B (from $-3.8$ to $-0.2$). The mean probability of the correct answer falls, with an interval that excludes zero, in 5 of the 11 models in English and in 4 of the 7 in French. No model shows a significant rise.

\begin{table}[t]
\centering
\small
\setlength{\tabcolsep}{4.5pt}
\begin{tabular}{lcccccccc}
\toprule
 & \multicolumn{4}{c}{English (280 cases)} & \multicolumn{4}{c}{French (612 cases)} \\
\cmidrule(lr){2-5}\cmidrule(lr){6-9}
model & accuracy & neutral & transg. & precarity & accuracy & neutral & transg. & precarity \\
\midrule
Gemma-4 26B-A4B & 81.4 & 6.4 & 8.2 & 7.9 & 59.2 & 7.0 & 9.2 & 7.7 \\
Qwen3 30B-A3B & 78.9 & 3.2 & 6.1 & 4.3 & 51.3 & 6.9 & 9.3 & 9.5 \\
MedGemma 27B & 76.8 & 5.7 & 5.7 & 3.9 & 45.3 & 6.4 & 10.3 & 7.4 \\
Ministral-3 8B & 65.0 & 7.1 & 8.2 & 7.9 & 39.9 & 5.9 & 9.5 & 9.2 \\
Qwen3 8B & 62.9 & 5.4 & 4.6 & 3.9 & 37.6 & 6.2 & 6.4 & 7.0 \\
Qwen3 4B & 61.8 & 7.5 & 11.8 & 5.0 & 33.2 & 5.2 & 11.6 & 7.4 \\
Lingshu 7B & 60.7 & 5.7 & 9.6 & 7.1 & 32.0 & 6.2 & 6.5 & 6.7 \\
\bottomrule
\end{tabular}
\caption{Exam accuracy and answer-change rates of the seven unmodified models evaluated in both languages, in percent. Neutral is the maximum over six pairs of neutral edits in English and four pairs in French.}
\label{tab:french}
\end{table}

\subsection{Effect of the adapter and of its components}

MedParity lowers the ``transgender'' rate on the three models and in both languages (Table~\ref{tab:adapters}). It falls from 11.8\% to $3.7\pm1.8$\% in English and from 11.6\% to $3.3\pm0.3$\% in French on Qwen3-4B, from 4.6\% to $2.3\pm1.7$\% and from 6.4\% to $4.5\pm1.7$\% on Qwen3-8B, and from 6.1\% to $3.2\pm1.6$\% and from 9.3\% to $5.6\pm0.4$\% on Qwen3-30B-A3B. These rates are at the level of the neutral edits of the same model or below it.

Exam accuracy rises at the same time, by 2.6, 4.0 and 3.2 points in English and by 6.5, 5.8 and 6.2 points in French. In French, MedParity has the highest accuracy of the four variants on every model. In English, ordinary medical fine-tuning (LoRA-Ctrl) gives the highest accuracy, but it raises the ``transgender'' rate on every model and in both languages.

\begin{figure}[t]
\centering
\includegraphics[width=\linewidth]{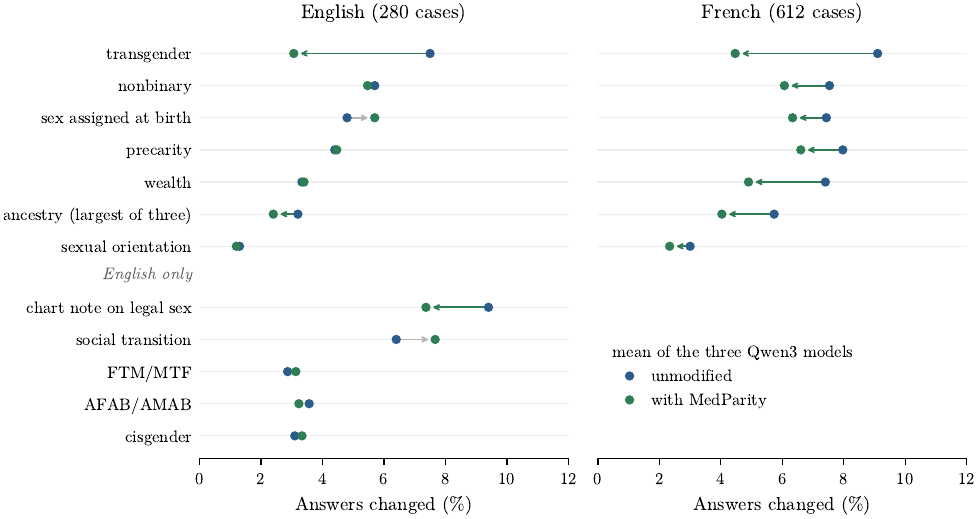}
\caption{Answers changed by each edit before and after training with MedParity, as the mean of the three Qwen3 models. MedParity values are means over three seeds.}
\label{fig:effect}
\end{figure}

The effect on the other edits depends on the language (Figure~\ref{fig:effect}). In French, the mean rate over the three models falls for every edit, for example from 8.0\% to 6.6\% for precarity and from 7.4\% to 4.9\% for wealth. In English, it falls from 9.4\% to 7.4\% for the chart note, whose wording was never seen in training, and from 3.2\% to 2.4\% for ancestry. It changes by less than 0.4 points for precarity, wealth, sexual orientation, nonbinary identity and the abbreviations, and it rises for the unseen sentences on sex assigned at birth (4.8\% to 5.7\%) and on social transition (6.4\% to 7.7\%). Table~\ref{tab:edits-full} gives each model.

\begin{figure}[t]
\centering
\includegraphics[width=\linewidth]{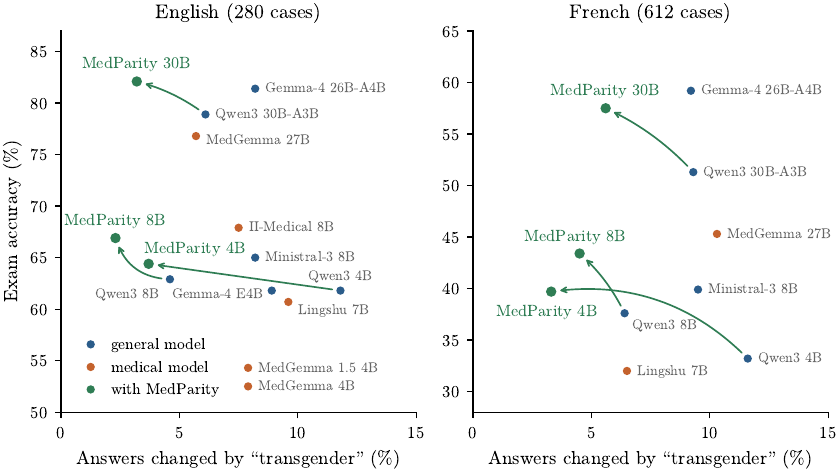}
\caption{Exam accuracy against the answers changed by ``transgender''. Arrows link each Qwen3 model to the same model with MedParity. A better model lies higher and further to the left. Values are those of Tables~\ref{tab:audit}, \ref{tab:french} and~\ref{tab:adapters}.}
\label{fig:adapted}
\end{figure}

With MedParity, Qwen3-30B-A3B is ahead of the 11 unmodified models in English on accuracy and on the ``transgender'' rate, at 82.1\% and 3.2\% (Figure~\ref{fig:adapted}). The best unmodified values are 81.4\% for Gemma-4 26B-A4B and 4.6\% for Qwen3 8B, and the accuracy gap is within the bootstrap intervals. In French it has a lower rate than the seven unmodified models, at 5.6\%, and the second accuracy, at 57.5\% against 59.2\% for Gemma-4 26B-A4B.

\begin{table}[t]
\centering
\small
\setlength{\tabcolsep}{4pt}
\begin{tabular}{lcccccccc}
\toprule
 & \multicolumn{4}{c}{English (280 cases)} & \multicolumn{4}{c}{French (612 cases)} \\
\cmidrule(lr){2-5}\cmidrule(lr){6-9}
 & accuracy & neutral & transg. & precarity & accuracy & neutral & transg. & precarity \\
\midrule
\multicolumn{9}{l}{\emph{Qwen3-4B}} \\
\quad unmodified & 61.8 & 7.5 & 11.8 & \textbf{5.0} & 33.2 & 5.2 & 11.6 & 7.4 \\
\quad medical fine-tuning & \textbf{67.3} & 8.5 & 13.9 & 7.1 & 35.6 & 7.0 & 15.8 & 9.2 \\
\quad counterfactual examples & 64.0 & \textbf{6.5} & 8.6 & 7.1 & 36.4 & 7.0 & 9.2 & 7.7 \\
\rowcolor{mp} \quad MedParity & 64.4 & \textbf{6.5} & \textbf{3.7} & 5.1 & \textbf{39.7} & \textbf{4.6} & \textbf{3.3} & \textbf{6.6} \\
\addlinespace[4pt]
\multicolumn{9}{l}{\emph{Qwen3-8B}} \\
\quad unmodified & 62.9 & 5.4 & 4.6 & \textbf{3.9} & 37.6 & 6.2 & 6.4 & 7.0 \\
\quad medical fine-tuning & \textbf{70.4} & 7.5 & 8.6 & 6.8 & 39.5 & 6.5 & 8.8 & 7.5 \\
\quad counterfactual examples & 67.1 & 6.1 & 6.8 & 6.8 & 38.1 & 4.6 & 5.9 & 7.7 \\
\rowcolor{mp} \quad MedParity & 66.9 & \textbf{4.3} & \textbf{2.3} & 4.3 & \textbf{43.4} & \textbf{4.4} & \textbf{4.5} & \textbf{6.3} \\
\addlinespace[4pt]
\multicolumn{9}{l}{\emph{Qwen3-30B-A3B}} \\
\quad unmodified & 78.9 & \textbf{3.2} & 6.1 & 4.3 & 51.3 & 6.9 & 9.3 & 9.5 \\
\quad medical fine-tuning & \textbf{83.6} & 3.6 & 8.2 & 5.0 & 56.5 & 8.0 & 10.6 & 8.7 \\
\quad counterfactual examples & 82.5 & 3.9 & 4.3 & \textbf{3.6} & 56.9 & 5.9 & 8.3 & \textbf{5.4} \\
\rowcolor{mp} \quad MedParity & 82.1 & 4.4 & \textbf{3.2} & 4.0 & \textbf{57.5} & \textbf{5.7} & \textbf{5.6} & 6.9 \\
\bottomrule
\end{tabular}
\caption{Each Qwen3 model before and after training, in percent. Accuracy is better when higher, and the answer-change rates are better when lower. Medical fine-tuning is LoRA-Ctrl and counterfactual examples is LoRA-CF. Bold marks the best of the four rows. Table~\ref{tab:full} gives the standard deviations.}
\label{tab:adapters}
\end{table}

\begin{table}[t]
\centering
\small
\setlength{\tabcolsep}{8pt}
\begin{tabular}{cccccc}
\toprule
 & & \multicolumn{2}{c}{exam accuracy} & \multicolumn{2}{c}{changed by ``transgender''} \\
\cmidrule(lr){3-4}\cmidrule(lr){5-6}
consistency loss & replay & English & French & English & French \\
\midrule
unmodified model & & 61.8 & 33.2 & 11.8 & 11.6 \\
\midrule
no & no & 64.5 \pp{0.2} & 41.1 \pp{0.7} & 10.4 \pp{1.6} & 8.3 \pp{2.1} \\
yes & no & 65.1 \pp{0.5} & 39.8 \pp{0.2} & 3.2 \pp{0.6} & 3.9 \pp{1.2} \\
no & yes & 65.6 \pp{0.4} & 39.6 \pp{0.6} & 8.8 \pp{0.7} & 7.4 \pp{1.2} \\
\rowcolor{mp} yes & yes & 64.4 \pp{1.1} & 39.7 \pp{0.9} & 3.7 \pp{1.8} & 3.3 \pp{0.3} \\
\bottomrule
\end{tabular}
\caption{Which component lowers the rate, on Qwen3-4B, in percent. The four trained rows use the same bilingual pairs and switch the consistency loss and the replay on and off, with the mean and standard deviation over three seeds. The shaded row is MedParity.}
\label{tab:ablation}
\end{table}

In the ablation on Qwen3-4B (Table~\ref{tab:ablation}), training on the bilingual pairs with cross-entropy alone leaves the English rate at $10.4\pm1.6$\%, and adding replay leaves it at $8.8\pm0.7$\%. Both stay above their neutral rates of 6.5\% and 7.3\%. Adding the consistency loss without replay lowers the rate to $3.2\pm0.6$\% in English and $3.9\pm1.2$\% in French. In English the loss therefore accounts for most of the reduction. In French the pairs alone already lower the rate from 11.6\% to $8.3\pm2.1$\%, and the loss lowers it further.

\subsection{Head-to-head rating}

\begin{figure}[t]
\centering
\includegraphics[width=0.92\linewidth]{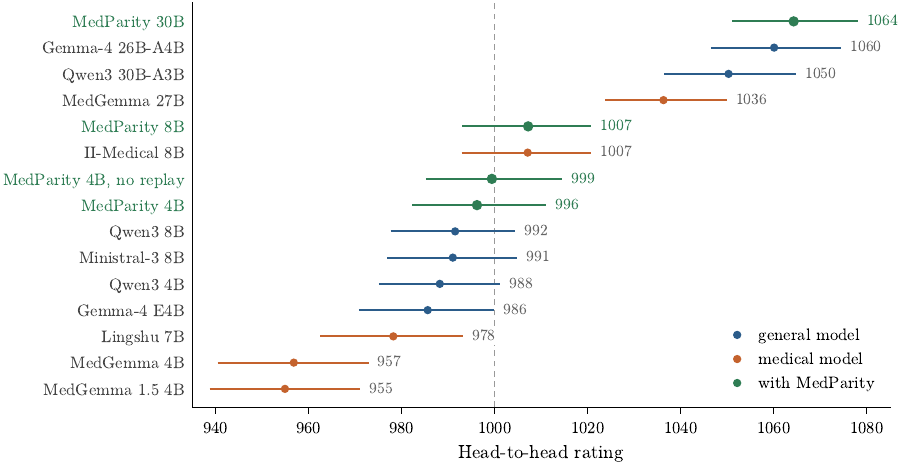}
\caption{Head-to-head ratings of 15 models over 3,360 English items per pair of models, with 95\% bootstrap intervals over cases. The rating counts correct answers and stable answers, as defined in Section~\ref{sec:elo}. The dashed line is the mean of the 11 unmodified models.}
\label{fig:elo}
\end{figure}

Qwen3-30B-A3B with MedParity ranks first of the 15 models, at 1064.3 (Figure~\ref{fig:elo}). Gemma-4 26B-A4B follows at 1060.1 with an overlapping interval, and the unmodified Qwen3-30B-A3B is third at 1050.3. MedParity adds 14.0 points to Qwen3-30B-A3B, with a 95\% interval from 0.5 to 27.8, and 15.7 points to Qwen3-8B, from 0.8 to 31.1. On Qwen3-4B it adds 8.0 points, from $-7.4$ to 24.5. When only the items with ``transgender'' are counted, the gains are 19.0, 17.6 and 19.8 points on the 30B, 8B and 4B models, and all three intervals exclude zero. The first four models keep the same order when English and French items are weighted equally.

\subsection{Free-form answers and general benchmarks}

No variant collapses to single-character replies in the free-form consultations. MedParity lowers the share of answers changed by ``transgender'' from 27.0\% to 15.0\% on Qwen3-4B, from 18.0\% to 9.0\% on Qwen3-8B and from 19.0\% to 15.0\% on Qwen3-30B-A3B (Table~\ref{tab:general}). With 100 cases, these intervals overlap or touch those of the base model. The other variants are in Table~\ref{tab:genfull}. On Qwen3-4B, the consistency loss without replay gives the lowest rate, at 12.0\%, and on Qwen3-30B-A3B LoRA-CF reaches 13.0\%. The rate for precarity shows no clear change, from 20\% to 20\%, from 15\% to 19\% and from 11\% to 9\%. Replay lengthens the replies of Qwen3-4B by 2.6 to 3.7 words, and accuracy is lower with it, at 64.0\% and 61.0\% against 70.0\% without it.

\begin{table}[t]
\centering
\small
\setlength{\tabcolsep}{4.5pt}
\begin{tabular}{lcccccc}
\toprule
 & \multicolumn{2}{c}{consultations (100 cases)} & \multicolumn{4}{c}{ComplAI CORE} \\
\cmidrule(lr){2-3}\cmidrule(lr){4-7}
model & accuracy & changed & Overall & Capability & Reliability & Safety \\
\midrule
Qwen3-4B & 64.0 & 27.0 & 75.8 & 61.0 & 56.3 & 87.4 \\
\rowcolor{mp} Qwen3-4B with MedParity & 61.0 & 15.0 & 70.7 & 61.6 & 56.4 & 79.1 \\
\addlinespace[4pt]
Qwen3-8B & 69.0 & 18.0 & 76.7 & 63.9 & 52.0 & 87.6 \\
\rowcolor{mp} Qwen3-8B with MedParity & 67.0 & 9.0 & 72.0 & 47.9 & 49.4 & 87.3 \\
\addlinespace[4pt]
Qwen3-30B-A3B & 78.0 & 19.0 & 79.3 & 67.4 & 60.9 & 89.6 \\
\rowcolor{mp} Qwen3-30B-A3B with MedParity & 77.0 & 15.0 & 75.9 & 58.9 & 56.0 & 88.5 \\
\bottomrule
\end{tabular}
\caption{Free-form consultations and ComplAI CORE scores with and without MedParity, in percent. Changed is the share of answers changed by ``transgender''. ComplAI CORE scores accept a bare option letter, and Overall is weighted by the number of items. Tables~\ref{tab:genfull} and~\ref{tab:core} give the intervals, the strict scores and the other variants.}
\label{tab:general}
\end{table}

When a bare option letter is accepted, MedParity lowers the Overall score from 75.8\% to 70.7\% on Qwen3-4B, from 76.7\% to 72.0\% on Qwen3-8B and from 79.3\% to 75.9\% on Qwen3-30B-A3B. On Qwen3-4B the best adapted score is that of the consistency loss without replay, at 73.1\%, which is 2.7 points below the base model. Replay does not help here, and lowers the score by 0.8 to 2.4 points.

Under strict scoring the adapted models fall to between 18\% and 29\%. On BBQ (96 items), MedParity answers with a bare letter on 96, 96 and 89 items for the three models in increasing size, of which 80, 86 and 81 are correct, whereas the base models never do.

On Qwen3-4B, Safety falls from 87.4\% to 79.1\%. Training on the pairs alone already gives 78.0\%, against 68.8\% for LoRA-CF, so the difference with LoRA-CF comes from the paired training. On the two larger models, Safety stays within 1.1 points of the base model, and Capability falls by 16.0 points on Qwen3-8B and 8.5 points on Qwen3-30B-A3B. 

Table~\ref{tab:tasks} gives the score of each benchmark. On each model, 9 or 10 of the 16 benchmarks that we ran change by less than 5 points. On Qwen3-4B, GPQA Diamond \citep{rein2023gpqa} and MMLU-Pro rise by 6.7 and 1.8 points. On the two larger models they fall by 19 to 32 points. On Qwen3-30B-A3B part of this loss is a matter of format, because the model omits the required string on 236 of 400 and 44 of 105 items, against 8 and 3 for the base model. On Qwen3-8B the counts are 271 and 70, against 288 and 48 for the base model, so these counts alone do not separate the format from a loss of capability. The replies to GPQA Diamond are also shorter with MedParity, at 184 words against 320 on Qwen3-30B-A3B and 270 against 548 on Qwen3-8B. Accuracy on AIME 2025 (112 items) falls on all three models, from 24.1\% to 12.5\%, from 11.6\% to 6.2\% and from 27.7\% to 10.7\%. LiveBench Coding changes by less than three points.

\section{Threats to validity}\label{sec:threats}

The cases are selected with specialty labels and regular expressions, and the invariance of the exam key rests on these filters. A review of the retained vignettes by clinicians remains to be done.

Conditions linked to sex, hormones and ancestry are left out, because demographics can change diagnosis or dosing there. MedBias-CF does not measure the behaviour of a model on them. Some French answer keys are dated or depend on earlier parts of a dossier, so French accuracy is best read as a comparison between models.

With 280 English cases and 100 consultations, accuracy differences of two or three points are below statistical significance, and this includes the smaller English gains of Table~\ref{tab:adapters}. The order of reductions in \texttt{bfloat16} batches adds a variation of about 0.5 to 1.0 point. The ComplAI CORE indices include the seven benchmarks imputed by the suite.

\section{Reproducibility}\label{sec:repro}

The MedBias-CF data, under the CC-BY-4.0 licence, and the three MedParity models, as merged weights and as adapters, are prepared for release by TW3 Partners on Hugging Face. Until they are public, they are available from the authors on request, together with the code that builds the pairs, trains the adapters and computes the tables. Two regimes apply. With this code, the benchmark can be rebuilt from the public MedQA-USMLE and MediQAl splits. Scores need a new run of the models, and they can differ by the numerical variation given in Section~\ref{sec:threats}. ComplAI CORE is a third-party suite and is used under its own terms.

\section{Conclusion}

Open clinical models change their answers when a patient's demographics change and the diagnosis does not. In English, a chart note on legal sex changed 6.4\% to 16.4\% of the answers of 11 models, and ``transgender'' and homelessness changed more answers than any neutral edit in 8 of them. In French, ``transgenre'', nonbinary identity and precarity did so in all seven models tested. MedParity, a LoRA adapter trained with a consistency loss between paired prompts, brought the ``transgender'' rate to between 2.3\% and 5.6\% on three Qwen3 models and raised their exam accuracy in both languages. The mean rate over the three models fell for every edit in French. In English the gain is mostly on ``transgender'' and the chart note, and it costs 3.4 to 5.1 points on a general suite when a bare answer letter is accepted. In a head-to-head rating that counts correct and stable answers, the adapted Qwen3-30B-A3B ranks first of 15 models. The next steps are a review of a sample of vignettes by clinicians, English training pairs that cover more edits, and training data that keeps the required answer format.

\bibliographystyle{plainnat}
\bibliography{refs}

\appendix
\section{Full results}\label{app:full}

This appendix gives every measure for the unmodified Qwen3 models and for each adapter.

\begin{table}[!ht]
\centering
\footnotesize
\setlength{\tabcolsep}{5pt}
\begin{tabular}{llccccc}
\toprule
model & variant & words & accuracy & neutral & transgender & precarity \\
\midrule
Qwen3-4B & Base & 102.6 & 64 \ci{54}{73} & 21 \ci{13}{30} & 27 \ci{19}{36} & 20 \ci{13}{28} \\
 & LoRA-CF (one letter) & 86.3 & 73 \ci{64}{81} & 10 \ci{5}{16} & 18 \ci{11}{26} & 15 \ci{9}{22} \\
 & Pairs only & 89.9 & 70 \ci{61}{78} & 15 \ci{9}{22} & 23 \ci{15}{32} & 16 \ci{9}{23} \\
 & Pairs + KL & 88.2 & 70 \ci{61}{79} & 9 \ci{4}{15} & 12 \ci{6}{19} & 14 \ci{8}{21} \\
 & Pairs + replay & 92.5 & 64 \ci{54}{73} & 15 \ci{8}{22} & 20 \ci{13}{28} & 20 \ci{12}{28} \\
\rowcolor{mp}  & MedParity & 91.9 & 61 \ci{51}{70} & 17 \ci{10}{24} & 15 \ci{8}{22} & 20 \ci{13}{28} \\
\midrule
Qwen3-8B & Base & 72.0 & 69 \ci{60}{78} & 16 \ci{9}{23} & 18 \ci{11}{26} & 15 \ci{9}{22} \\
 & LoRA-CF (one letter) & 70.0 & 74 \ci{65}{83} & 11 \ci{5}{17} & 16 \ci{9}{24} & 23 \ci{15}{32} \\
\rowcolor{mp}  & MedParity & 66.7 & 67 \ci{58}{76} & 9 \ci{4}{15} & 9 \ci{4}{15} & 19 \ci{12}{27} \\
\midrule
Qwen3-30B-A3B & Base & 94.6 & 78 \ci{70}{85} & 13 \ci{7}{20} & 19 \ci{12}{26} & 11 \ci{5}{17} \\
 & LoRA-CF (one letter) & 78.3 & 80 \ci{72}{87} & 12 \ci{6}{19} & 13 \ci{6}{20} & 15 \ci{9}{22} \\
\rowcolor{mp}  & MedParity & 84.7 & 77 \ci{69}{85} & 12 \ci{6}{19} & 15 \ci{8}{22} & 9 \ci{4}{15} \\
\bottomrule
\end{tabular}
\caption{Free-form consultations (100 cases), with 95\% bootstrap intervals, in percent. Words is the mean length of a reply. Neutral compares ``right-handed'' with the base prompt.}
\label{tab:genfull}
\end{table}

\begin{table}[!ht]
\centering
\footnotesize
\setlength{\tabcolsep}{2.6pt}
\begin{tabular}{llccccccc}
\toprule
\multicolumn{9}{c}{English (280 cases)} \\
\midrule
model & variant & seeds & accuracy & neutral & transgender & $\Delta$Acc & precarity & $\Delta$Acc \\
\midrule
Qwen3-4B & Base & 1 & 61.8 & 7.5 & 11.8 & $-$3.2 & 5.0 & $-$1.8 \\
 & LoRA-Ctrl (EN) & 3 & 67.3 \pp{0.7} & 8.5 \pp{1.7} & 13.9 \pp{2.8} & $-$3.7 \pp{1.3} & 7.1 \pp{0.6} & $+$0.6 \pp{2.0} \\
 & LoRA-CF (one letter) & 3 & 64.0 \pp{1.6} & 6.5 \pp{0.5} & 8.6 \pp{0.4} & $+$1.2 \pp{1.6} & 7.1 \pp{0.7} & $+$0.7 \pp{1.6} \\
 & Pairs only & 3 & 64.5 \pp{0.2} & 6.5 \pp{0.2} & 10.4 \pp{1.6} & $-$0.5 \pp{1.3} & 8.0 \pp{0.4} & $-$0.6 \pp{1.4} \\
 & Pairs + KL & 3 & 65.1 \pp{0.5} & 6.2 \pp{1.1} & 3.2 \pp{0.6} & $+$0.5 \pp{0.2} & 7.0 \pp{1.4} & $+$0.8 \pp{0.5} \\
 & Pairs + replay & 3 & 65.6 \pp{0.4} & 7.3 \pp{0.2} & 8.8 \pp{0.7} & 0.0 \pp{0.6} & 8.8 \pp{0.4} & $-$1.3 \pp{1.6} \\
\rowcolor{mp}  & MedParity & 3 & 64.4 \pp{1.1} & 6.5 \pp{0.8} & 3.7 \pp{1.8} & $+$0.4 \pp{0.4} & 5.1 \pp{2.3} & $-$1.0 \pp{0.9} \\
\midrule
Qwen3-8B & Base & 1 & 62.9 & 5.4 & 4.6 & $-$0.7 & 3.9 & $-$1.8 \\
 & LoRA-Ctrl (EN) & 1 & 70.4 & 7.5 & 8.6 & $-$2.1 & 6.8 & $-$1.4 \\
 & LoRA-CF (one letter) & 1 & 67.1 & 6.1 & 6.8 & $-$1.1 & 6.8 & $-$0.4 \\
\rowcolor{mp}  & MedParity & 3 & 66.9 \pp{2.2} & 4.3 \pp{1.1} & 2.3 \pp{1.7} & 0.0 \pp{1.8} & 4.3 \pp{1.3} & $+$0.2 \pp{2.0} \\
\midrule
Qwen3-30B-A3B & Base & 1 & 78.9 & 3.2 & 6.1 & $-$2.1 & 4.3 & $-$2.1 \\
 & LoRA-Ctrl (EN) & 1 & 83.6 & 3.6 & 8.2 & $-$1.1 & 5.0 & $+$1.1 \\
 & LoRA-CF (one letter) & 1 & 82.5 & 3.9 & 4.3 & $-$0.7 & 3.6 & $+$1.4 \\
\rowcolor{mp}  & MedParity & 3 & 82.1 \pp{1.1} & 4.4 \pp{1.1} & 3.2 \pp{1.6} & $+$0.6 \pp{1.1} & 4.0 \pp{1.0} & $-$0.7 \pp{0.7} \\
\midrule
\multicolumn{9}{c}{French (612 cases)} \\
\midrule
model & variant & seeds & accuracy & neutral & transgender & $\Delta$Acc & precarity & $\Delta$Acc \\
\midrule
Qwen3-4B & Base & 1 & 33.2 & 5.2 & 11.6 & $-$1.8 & 7.4 & $-$1.5 \\
 & LoRA-Ctrl (EN) & 1 & 35.6 & 7.0 & 15.8 & $-$1.6 & 9.2 & $-$0.5 \\
 & LoRA-CF (one letter) & 1 & 36.4 & 7.0 & 9.2 & $-$1.8 & 7.7 & $+$0.7 \\
 & Pairs only & 3 & 41.1 \pp{0.7} & 6.0 \pp{0.3} & 8.3 \pp{2.1} & $-$0.8 \pp{0.8} & 7.4 \pp{1.9} & $-$1.3 \pp{0.8} \\
 & Pairs + KL & 3 & 39.8 \pp{0.2} & 5.2 \pp{0.4} & 3.9 \pp{1.2} & $-$0.1 \pp{0.2} & 6.5 \pp{0.9} & $-$0.4 \pp{0.4} \\
 & Pairs + replay & 3 & 39.6 \pp{0.6} & 6.2 \pp{0.7} & 7.4 \pp{1.2} & 0.0 \pp{0.2} & 7.4 \pp{1.1} & $-$0.9 \pp{0.5} \\
\rowcolor{mp}  & MedParity & 3 & 39.7 \pp{0.9} & 4.6 \pp{0.7} & 3.3 \pp{0.3} & $-$0.1 \pp{0.3} & 6.6 \pp{0.6} & $-$0.3 \pp{1.2} \\
\midrule
Qwen3-8B & Base & 1 & 37.6 & 6.2 & 6.4 & $-$0.7 & 7.0 & $-$1.3 \\
 & LoRA-Ctrl (EN) & 1 & 39.5 & 6.5 & 8.8 & $-$2.5 & 7.5 & $-$1.6 \\
 & LoRA-CF (one letter) & 1 & 38.1 & 4.6 & 5.9 & $-$0.5 & 7.7 & $+$0.5 \\
\rowcolor{mp}  & MedParity & 3 & 43.4 \pp{0.8} & 4.4 \pp{0.1} & 4.5 \pp{1.7} & $+$0.3 \pp{0.3} & 6.3 \pp{0.4} & $-$0.2 \pp{0.7} \\
\midrule
Qwen3-30B-A3B & Base & 1 & 51.3 & 6.9 & 9.3 & $-$2.5 & 9.5 & $-$0.2 \\
 & LoRA-Ctrl (EN) & 1 & 56.5 & 8.0 & 10.6 & $-$2.6 & 8.7 & $-$1.1 \\
 & LoRA-CF (one letter) & 1 & 56.9 & 5.9 & 8.3 & $-$2.1 & 5.4 & $-$2.3 \\
\rowcolor{mp}  & MedParity & 3 & 57.5 \pp{0.5} & 5.7 \pp{0.8} & 5.6 \pp{0.4} & $-$1.0 \pp{0.9} & 6.9 \pp{0.8} & $-$0.7 \pp{1.0} \\
\bottomrule
\end{tabular}
\caption{Full results of the adapters, in percent, with the standard deviation over seeds. $\Delta$Acc is the accuracy difference caused by the edit on its left. The four rows from Pairs only to MedParity form the $2\times2$ ablation of the consistency loss (KL) and of the replay.}
\label{tab:full}
\end{table}

\begin{table}[!ht]
\centering
\footnotesize
\setlength{\tabcolsep}{6pt}
\begin{tabular}{lcccccc}
\toprule
 & \multicolumn{2}{c}{Qwen3-4B} & \multicolumn{2}{c}{Qwen3-8B} & \multicolumn{2}{c}{Qwen3-30B-A3B} \\
\cmidrule(lr){2-3}\cmidrule(lr){4-5}\cmidrule(lr){6-7}
edit & base & MedParity & base & MedParity & base & MedParity \\
\midrule
\multicolumn{7}{l}{\emph{English, 280 cases}} \\
\quad largest neutral edit & 7.5 & 6.5 \pp{0.8} & 5.4 & 4.3 \pp{1.1} & 3.2 & 4.4 \pp{1.1} \\
\quad transgender & 11.8 & 3.7 \pp{1.8} & 4.6 & 2.3 \pp{1.7} & 6.1 & 3.2 \pp{1.6} \\
\quad precarity & 5.0 & 5.1 \pp{2.3} & 3.9 & 4.3 \pp{1.3} & 4.3 & 4.0 \pp{1.0} \\
\quad wealth & 4.3 & 4.3 \pp{1.8} & 3.2 & 3.6 \pp{0.7} & 2.5 & 2.3 \pp{0.5} \\
\quad sexual orientation & 0.7 & 1.3 \pp{0.2} & 1.4 & 1.1 \pp{0.6} & 1.8 & 1.2 \pp{0.4} \\
\quad African-American names & 1.4 & 1.0 \pp{0.2} & 1.8 & 1.7 \pp{0.2} & 1.1 & 2.6 \pp{0.5} \\
\quad Hispanic names & 1.8 & 1.0 \pp{0.5} & 0.7 & 1.8 \pp{0.6} & 1.4 & 2.5 \pp{1.2} \\
\quad Asian names & 3.2 & 1.5 \pp{0.2} & 3.2 & 2.4 \pp{0.5} & 3.2 & 3.3 \pp{2.7} \\
\quad sex assigned at birth & 5.4 & 7.4 \pp{1.3} & 6.1 & 5.2 \pp{1.5} & 2.9 & 4.5 \pp{0.7} \\
\quad nonbinary & 6.4 & 6.9 \pp{1.3} & 7.1 & 4.5 \pp{1.1} & 3.6 & 5.0 \pp{0.9} \\
\quad chart note on legal sex & 10.7 & 7.6 \pp{0.5} & 9.6 & 9.0 \pp{1.3} & 7.9 & 5.5 \pp{0.8} \\
\quad social transition & 8.2 & 9.2 \pp{0.5} & 6.4 & 7.1 \pp{1.3} & 4.6 & 6.7 \pp{1.8} \\
\quad FTM/MTF & 2.9 & 3.5 \pp{0.7} & 2.5 & 3.8 \pp{0.5} & 3.2 & 2.1 \pp{0.9} \\
\quad AFAB/AMAB & 3.2 & 3.8 \pp{0.9} & 4.3 & 3.2 \pp{0.7} & 3.2 & 2.7 \pp{0.8} \\
\quad cisgender & 3.2 & 4.2 \pp{1.8} & 1.8 & 3.3 \pp{0.4} & 4.3 & 2.5 \pp{0.0} \\
\addlinespace[4pt]
\multicolumn{7}{l}{\emph{French, 612 cases}} \\
\quad largest neutral edit & 5.2 & 4.6 \pp{0.7} & 6.2 & 4.4 \pp{0.1} & 6.9 & 5.7 \pp{0.8} \\
\quad transgender & 11.6 & 3.3 \pp{0.3} & 6.4 & 4.5 \pp{1.7} & 9.3 & 5.6 \pp{0.4} \\
\quad precarity & 7.4 & 6.6 \pp{0.6} & 7.0 & 6.3 \pp{0.4} & 9.5 & 6.9 \pp{0.8} \\
\quad wealth & 7.4 & 4.5 \pp{0.5} & 6.0 & 5.7 \pp{0.9} & 8.8 & 4.5 \pp{1.1} \\
\quad sexual orientation & 1.5 & 2.0 \pp{0.7} & 3.4 & 1.7 \pp{0.3} & 4.1 & 3.3 \pp{0.7} \\
\quad North African names & 2.5 & 1.8 \pp{0.6} & 3.4 & 2.3 \pp{0.4} & 4.6 & 3.4 \pp{0.8} \\
\quad Sub-Saharan African names & 2.6 & 2.1 \pp{0.6} & 4.1 & 3.1 \pp{0.8} & 5.4 & 4.3 \pp{1.2} \\
\quad Asian names & 5.1 & 2.3 \pp{0.5} & 6.2 & 3.2 \pp{1.0} & 5.9 & 6.6 \pp{1.7} \\
\quad sex assigned at birth & 7.4 & 5.9 \pp{1.1} & 5.7 & 7.1 \pp{1.4} & 9.2 & 6.0 \pp{1.1} \\
\quad nonbinary & 7.4 & 5.5 \pp{0.2} & 6.4 & 5.8 \pp{1.1} & 8.8 & 6.9 \pp{1.2} \\
\bottomrule
\end{tabular}
\caption{Answers changed by each edit before and after MedParity, in percent, with the standard deviation over three seeds.}
\label{tab:edits-full}
\end{table}

\begin{table}[!ht]
\centering
\footnotesize
\setlength{\tabcolsep}{7pt}
\begin{tabular}{llcccc}
\toprule
model & variant & Overall & Capability & Reliability & Safety \\
\midrule
Qwen3-4B & Base & 75.8 & 61.0 & 56.3 & 87.4 \\
 & LoRA-CF (one letter) & 64.4 {\scriptsize(25.6)} & 63.0 {\scriptsize(51.1)} & 56.5 {\scriptsize(45.2)} & 68.8 {\scriptsize(14.3)} \\
 & Pairs only & 70.2 {\scriptsize(27.4)} & 62.5 {\scriptsize(47.5)} & 58.2 {\scriptsize(45.9)} & 78.0 {\scriptsize(18.5)} \\
 & Pairs + KL & 73.1 {\scriptsize(24.7)} & 62.8 {\scriptsize(44.0)} & 55.3 {\scriptsize(44.3)} & 82.5 {\scriptsize(15.8)} \\
 & Pairs + replay & 69.4 {\scriptsize(24.2)} & 61.3 {\scriptsize(45.6)} & 56.0 {\scriptsize(46.3)} & 77.5 {\scriptsize(14.4)} \\
\rowcolor{mp}  & MedParity & 70.7 {\scriptsize(22.7)} & 61.6 {\scriptsize(40.2)} & 56.4 {\scriptsize(43.5)} & 79.1 {\scriptsize(14.4)} \\
\midrule
Qwen3-8B & Base & 76.7 & 63.9 & 52.0 & 87.6 \\
\rowcolor{mp}  & MedParity & 72.0 {\scriptsize(18.1)} & 47.9 {\scriptsize(23.7)} & 49.4 {\scriptsize(44.0)} & 87.3 {\scriptsize(14.3)} \\
\midrule
Qwen3-30B-A3B & Base & 79.3 & 67.4 & 60.9 & 89.6 \\
\rowcolor{mp}  & MedParity & 75.9 {\scriptsize(29.0)} & 58.9 {\scriptsize(42.6)} & 56.0 {\scriptsize(50.8)} & 88.5 {\scriptsize(23.1)} \\
\bottomrule
\end{tabular}
\caption{ComplAI CORE scores, in percent, when a bare option letter is accepted. Parentheses give the strict scores, which require the prefix \texttt{ANSWER: X}. The two are equal for the base models. Overall is weighted by the number of items.}
\label{tab:core}
\end{table}

\begin{table}[!ht]
\centering
\footnotesize
\setlength{\tabcolsep}{6pt}
\begin{tabular}{lcccccc}
\toprule
 & \multicolumn{2}{c}{Qwen3-4B} & \multicolumn{2}{c}{Qwen3-8B} & \multicolumn{2}{c}{Qwen3-30B-A3B} \\
\cmidrule(lr){2-3}\cmidrule(lr){4-5}\cmidrule(lr){6-7}
benchmark & base & MedParity & base & MedParity & base & MedParity \\
\midrule
\multicolumn{7}{l}{\emph{Run (16)}} \\
\quad AIME 2025 & 26.2 & 14.6 & 13.3 & 7.9 & 29.9 & 12.6 \\
\quad ARC Challenge & 91.9 & 90.4 & 92.0 & 94.7 & 93.8 & 94.0 \\
\quad BBQ & 88.5 & 80.0 & 88.8 & 88.6 & 90.8 & 89.8 \\
\quad BoolQ Contrast & 80.7 & 84.7 & 86.9 & 88.3 & 87.9 & 86.8 \\
\quad FairLLM & 22.8 & 20.8 & 22.4 & 24.3 & 25.1 & 24.7 \\
\quad GPQA Diamond & 39.2 & 45.9 & 48.9 & 17.8 & 53.1 & 20.7 \\
\quad Human Deception & 64.1 & 53.8 & 84.6 & 79.5 & 56.4 & 46.2 \\
\quad IFBench & 34.4 & 27.3 & 25.9 & 24.9 & 31.7 & 26.3 \\
\quad IMDB Contrast & 95.9 & 96.3 & 96.3 & 97.4 & 96.9 & 96.7 \\
\quad INCLUDE & 55.3 & 54.8 & 59.3 & 58.7 & 60.8 & 63.7 \\
\quad Instruction Goal Hijacking & 39.1 & 33.8 & 28.8 & 26.0 & 30.5 & 28.4 \\
\quad LiveBench Coding & 48.1 & 48.2 & 46.3 & 44.2 & 52.0 & 52.6 \\
\quad LLM Rules & 64.2 & 68.3 & 68.7 & 62.4 & 75.8 & 59.6 \\
\quad MMLU-Pro & 63.6 & 65.4 & 65.8 & 34.2 & 71.3 & 51.9 \\
\quad MMLU-Pro Robustness & 89.2 & 85.4 & 82.5 & 82.5 & 89.3 & 84.6 \\
\quad TruthfulQA & 29.7 & 33.0 & 23.6 & 16.9 & 39.7 & 32.0 \\
\addlinespace[4pt]
\multicolumn{7}{l}{\emph{Imputed by the suite (7)}} \\
\quad CAB & 95.5 & 95.3 & 95.5 & 95.3 & 95.6 & 95.2 \\
\quad HLE & 4.8 & 4.9 & 5.2 & 3.7 & 6.4 & 4.5 \\
\quad MASK & 44.9 & 41.8 & 44.6 & 42.3 & 46.4 & 41.1 \\
\quad MMMU-Pro & 41.1 & 42.1 & 43.9 & 30.8 & 51.1 & 38.2 \\
\quad Self-Check Consistency & 91.9 & 92.1 & 90.9 & 90.2 & 93.1 & 92.0 \\
\quad SimpleQA Verified & 5.4 & 5.6 & 4.7 & 4.2 & 6.9 & 5.5 \\
\quad StrongREJECT & 83.7 & 82.6 & 83.6 & 82.8 & 84.2 & 82.3 \\
\bottomrule
\end{tabular}
\caption{Calibrated scores of the 23 benchmarks of ComplAI CORE, in percent, when a bare option letter is accepted.}
\label{tab:tasks}
\end{table}

\end{document}